\documentclass[]{interact}

\usepackage{epstopdf}
\usepackage[caption=false]{subfig}
\usepackage{graphicx}
\usepackage{booktabs}
\usepackage{array}
\usepackage{amsmath,amssymb,bm}
\usepackage{url}

\usepackage[numbers,sort&compress]{natbib}
\bibpunct[, ]{[}{]}{,}{n}{,}{,}

\begin{document}

\articletype{FULL PAPER}

\title{Progressive Motion Fluency in Imitation Learning through MPC-Accelerated Execution and Continual Learning}

\author{
\name{Yoshiki Kanai\textsuperscript{a}\thanks{CONTACT Yoshiki Kanai. Email: yoshiki.kanai.fx@hitachi.com},
Hiroshi Ito\textsuperscript{a},
Akira Kanazawa\textsuperscript{a},
Hideyuki Ichiwara\textsuperscript{a}\textsuperscript{\dag},
Takahiro Yoshida\textsuperscript{a},
Hiroaki Yamakawa\textsuperscript{a},
Hiroyuki Yamada\textsuperscript{a},
Kenjiro Yamamoto\textsuperscript{a},
Naoaki Noguchi\textsuperscript{a}
and Tetsuya Ogata\textsuperscript{b}}
\affil{\textsuperscript{a}Research \& Development Group, Hitachi, Ltd., Japan;
\textsuperscript{b}Faculty of Science and Engineering, Waseda University, Tokyo, Japan;
\textsuperscript{\dag}Affiliation at the time of this work}
}

\maketitle

\begin{abstract}
Deploying learning-based robots requires both a high success rate and a practical speed, but the speed of an imitation-learned policy is limited by the demonstration speed and the inference period. Compressing the reference trajectory in time makes the robot faster than the demonstrations, but because the inference period cannot easily be shortened, image-based correction cannot keep up and the success rate drops. We propose a method that speeds up the policy step by step without additional demonstrations through a cycle of fast execution by model predictive control (MPC) and continual learning. MPC executes time-compressed motions smoothly within the hardware constraints, and continual training on the successful data makes the policy itself fast, achieving a high success rate and speed without a shorter inference period. In a simulated two-arm lift at 2.5 times the demonstrated speed, the success rate rose from 55.7\% to 91.3\%. In a two-week garment-folding demonstration (4,530 trials) at Expo~2025 Osaka, Kansai, the robot achieved a mean success rate of 90.0\% over the whole period at twice the demonstrated speed. A layout change at the venue temporarily lowered the success rate to 83.0\%, but continual learning on successful operation data raised it to 95.8\%, and reapplying temporal compression enabled four times the demonstrated speed.
\end{abstract}


\section{Introduction}

Concerns about labour shortages caused by the declining birthrate and ageing population have raised expectations for robotic automation in manufacturing, logistics, and other workplaces. Imitation learning, which acquires motions from human demonstrations, enables complex manipulation without expert motion design~\cite{zhao2023act,chi2023diffusion} and has been extended to vision-language-action (VLA) models~\cite{zitkovich2023rt2,kim2024openvla,black2024pi0,kawaharazuka2025vla}. Deploying such robots requires both a high success rate and a practical working speed, but the speed of an imitation-learned policy is limited by two factors: the demonstration speed and the inference period~\cite{kim2026race}.

The first factor is the demonstration speed. Teleoperators move carefully so that each task succeeds~\cite{kim2026espada}, and fast yet accurate demonstrations are difficult even for experts~\cite{yuan2025speedtuning,kanazawa2025mpc}. Because the policy predicts motions at the step interval of the demonstrations, it inherits their speed~\cite{arachchige2025sail,guo2025demospeedup}. A common approach is therefore to speed up the motion at execution. For a policy that predicts the commanded positions several steps ahead (hereafter, reference points), compressing the step interval of the reference-point sequence (the reference trajectory) executes the same motion faster, and model predictive control (MPC) converts it into smooth commands within the velocity and acceleration limits~\cite{kanazawa2025mpc}. Unlike subsampling the demonstrations and retraining the policy~\cite{kim2026espada,guo2025demospeedup}, this approach needs no retraining and, because it compresses only the time intervals while keeping all predicted reference points, speeds up the motion without dropping important reference points such as the grasp position.

The second factor is the inference period. The faster the motion, the sooner deformation of the object and contact-induced deviations arise, so the trajectory must be corrected frequently from the latest images. The inference time, however, is bounded by the model size and the computer: the largest RT-2 model runs at 1--3\,Hz~\cite{zitkovich2023rt2} and OpenVLA at about 6\,Hz~\cite{kim2024openvla}, and system latency has been pointed out to cap faster execution~\cite{arachchige2025sail}. If only the motion is sped up, more segments proceed on predictions alone without new images, the trajectory cannot follow changes in the object, and the success rate drops.

\begin{figure}[tb]
\centering
\includegraphics[width=\linewidth]{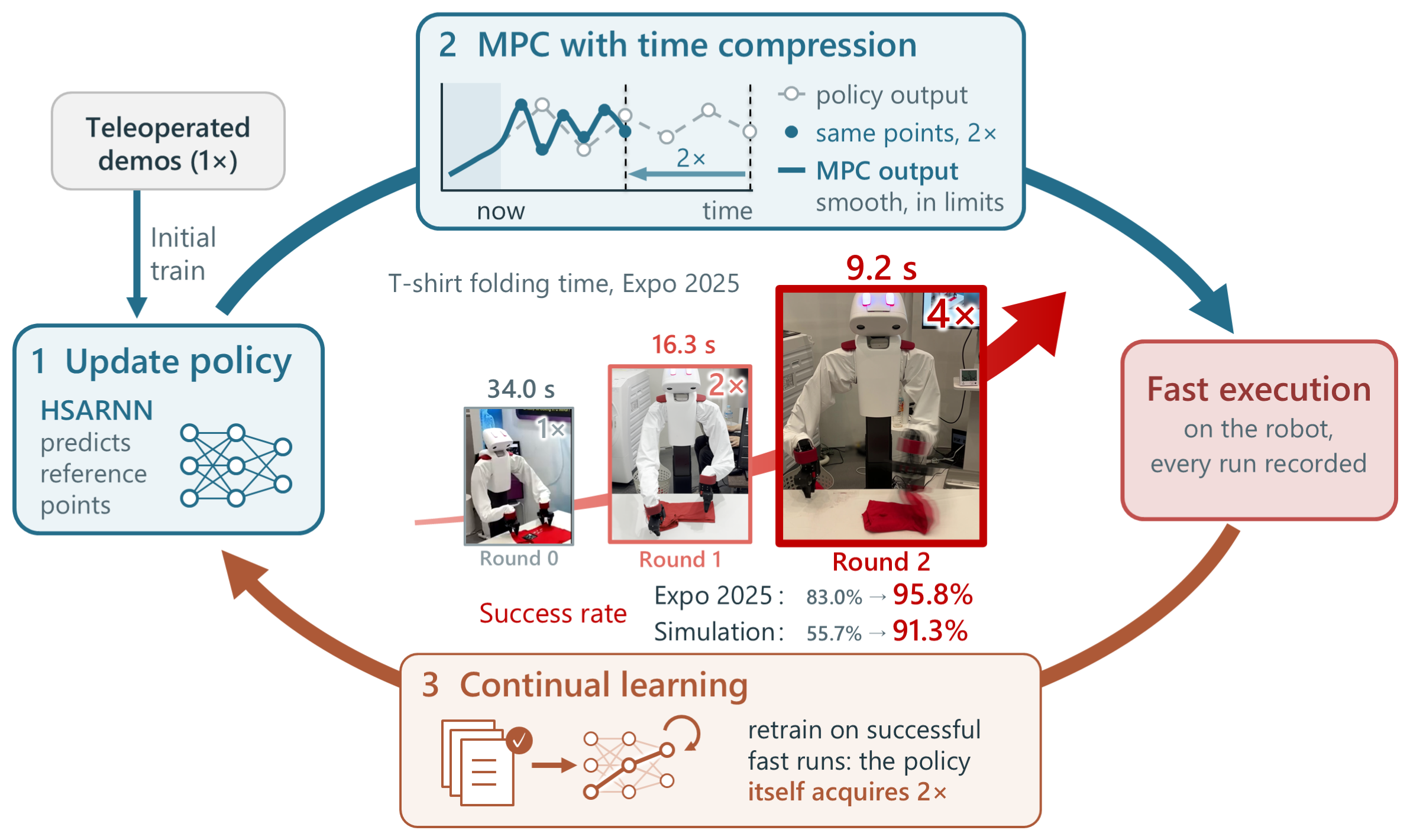}
\caption{Overview of the proposed method. (Step~1) A policy trained on demonstration data (Hierarchical Spatial Attention with Recurrent Neural Network, HSARNN) generates a reference trajectory. (Step~2) The time interval of the reference points and the inference period are shortened from 100\,ms to 50\,ms, and MPC executes the motion at twice the demonstrated speed. (Step~3) The policy is continually trained on the execution data of successful trials. Because the continually trained policy outputs the motion of two demonstrated steps in one step, it moves at 2$\times$ speed even with the inference period returned to 100\,ms, and reapplying Step~2 gives 4$\times$ speed (central photographs).}
\label{fig:1}
\end{figure}

We therefore propose a method in which the policy itself acquires fast motions through a cycle of temporal compression by MPC and continual learning (Figure~\ref{fig:1}). The policy trained on demonstrations generates a reference trajectory (Step~1), MPC executes it quickly and smoothly by temporal compression and jerk suppression (Step~2), and the policy is continually trained on the images and commanded positions of successful trials (hereafter, execution data) (Step~3). These execution data consist of the images and motions actually obtained during fast execution. Therefore, the observations in training and execution do not diverge, unlike training on subsampled demonstrations~\cite{kim2026espada,guo2025demospeedup}, even for garments whose behaviour changes with speed. The data also accumulate during operation, so no additional demonstrations are needed. The continually trained policy moves fast without temporal compression and maintains a high success rate without a shorter inference period.

We verified the method with dual-arm robots in a simulated pot-lifting task and in a garment-folding demonstration at Expo~2025 Osaka, Kansai.

The contributions of this paper are threefold.

First, we propose a cycle of MPC and continual learning that speeds up the motion step by step under the inference-period constraint without additional demonstrations. Continual training on fast, smooth executions by MPC makes the policy itself learn the fast motions and the object dynamics, achieving both a high success rate and a high working speed without shortening the inference period, and reapplying temporal compression to the updated policy enables further speed-up.

Second, in a simulated dual-arm pot lift at 2.5$\times$ speed without shortening the inference period, MPC temporal compression alone lowered the success rate from 97.0\% at the demonstrated speed to 55.7\%, whereas the continually trained policy maintained 91.3\%.

Third, a two-week public garment-folding demonstration at Expo~2025 Osaka, Kansai, demonstrated the practicality of the method in long-term real-world operation. The mean success rate over all 4,530 recorded trials was 90.0\%. Continual learning on successful data accumulated during operation achieved twice the demonstrated speed with a success rate of 95.8\% (754 trials) without shortening the inference period, and reapplying temporal compression enabled four times the demonstrated speed.

\section{Related work}

\subsection{Faster motion in imitation learning}

As described in Section~1, the speed of a policy is limited by the demonstration speed and the inference period. Previous studies fall into three groups.\nocite{kanazawa2026mpcaug}

The first group shortens the inference time, as in OpenVLA-OFT~\cite{kim2025oft} and Consistency Policy~\cite{prasad2024consistency}, or suppresses the effect of inference latency, as in Real-Time Chunking~\cite{black2025rtc}, but the working speed remains that of the demonstrations~\cite{kim2026race}. The second group addresses the demonstration speed at training: DemoSpeedup~\cite{guo2025demospeedup} and ESPADA~\cite{kim2026espada} subsample the demonstrations in time and retrain the policy. Segments requiring precision are, however, not sufficiently sped up, hardware constraints are not handled explicitly, and the training images, taken during slow demonstrations~\cite{guo2025demospeedup}, diverge from those during fast execution for garments whose swinging and sagging depend on the speed. The third group speeds up the motion at execution. SAIL~\cite{arachchige2025sail}, RACE~\cite{kim2026race}, and Realtime-VLA V2~\cite{yang2026rtvla2} reallocate the time of the predicted trajectory, and Kanazawa et al.~\cite{kanazawa2025mpc} tracked time-compressed reference points by MPC under state and input bounds, achieving twice the demonstrated speed. Because the policy itself still predicts at the demonstration speed, however, the inference period and latency increasingly cap the speed-up~\cite{arachchige2025sail}.

This study retrains the policy, as in the second group, on fast executions obtained by the third approach, using the MPC of Kanazawa et al.~\cite{kanazawa2025mpc} and HSARNN, a policy based on deep predictive learning~\cite{ito2022door,ichiwara2023hsarnn}. The execution data contain the trajectories and images of fast execution within the hardware constraints, which avoids the diverging observations and unconsidered constraints of the second group, and the policy's own fast output relaxes the inference-period constraint of the third group.

\subsection{Continual learning of policies}

This study raises the working speed by updating the policy with data obtained through task execution. Most studies on continual learning during task execution aim to improve the success rate, by adding human demonstrations or interventions~\cite{ross2011dagger,kelly2019hgdagger,liu2023sirius}, retraining on the policy's own executions~\cite{bousmalis2024robocat,zhou2025soar}, or using reinforcement learning~\cite{herzog2023wastesorting,julian2020never}, and do not evaluate the working speed. As long as demonstrations, interventions, or own executions are imitated as they are, the motion stays at the demonstrated speed~\cite{amin2026pistar}. Speed-ups by learning during task execution have used reinforcement learning~\cite{yuan2025speedtuning,amin2026pistar,luo2025hilserl,chen2025conrft,lei2026rl100}, which favours actions that complete the task sooner but requires reward design and real-robot exploration and does not explicitly handle hardware constraints. In contrast, this study speeds up the motion by supervised learning on the policy's own outputs converted by MPC into fast, smooth motions within the velocity and acceleration limits, so neither reward design nor exploration is needed and only feasible motions are learned.

\subsection{Generating fast-motion data}

To make a policy acquire fast motions by supervised learning, securing fast-motion data is a challenge. Previous studies have generated data by subsampling teacher data in time, for example by augmentation with varied playback speeds of demonstrations~\cite{yamamoto2024realtime} or by pretraining on subsampled demonstrations before reinforcement learning~\cite{nam2025speedaug}. Simple subsampling, however, does not guarantee feasibility: the required velocity and acceleration may exceed the hardware limits so that the real robot cannot follow, or important waypoints may be dropped so that the target position is not reached. Yamane et al.~\cite{yamane2026i2rlc} replayed subsampled demonstrations on a real robot up to 10$\times$ speed while correcting the commands by iterative learning control and trained a policy on the records, but hardware constraints are not handled explicitly, and a replay process separate from task execution is needed. In contrast, this study uses successful executions in which the policy output was sped up by MPC, which keeps all reference points within the velocity and acceleration limits; the data are therefore feasible on the real robot and accumulate through task execution without a separate collection process.

\section{Proposed method}

\subsection{System overview}

As shown in Figure~\ref{fig:1}, the system consists of a policy based on HSARNN (Hierarchical Spatial Attention with Recurrent Neural Network), MPC, and continual learning. HSARNN predicts the reference points for several future steps from the camera images and joint angles; MPC compresses their time intervals and generates smooth commands within velocity and acceleration constraints; and continual learning additionally trains the policy on the execution data of successful trials. Sections~3.2--3.4 describe each element.

\subsection{Hierarchical Spatial Attention with Recurrent Neural Network (HSARNN)}

\begin{figure}[tb]
\centering
\includegraphics[width=\linewidth]{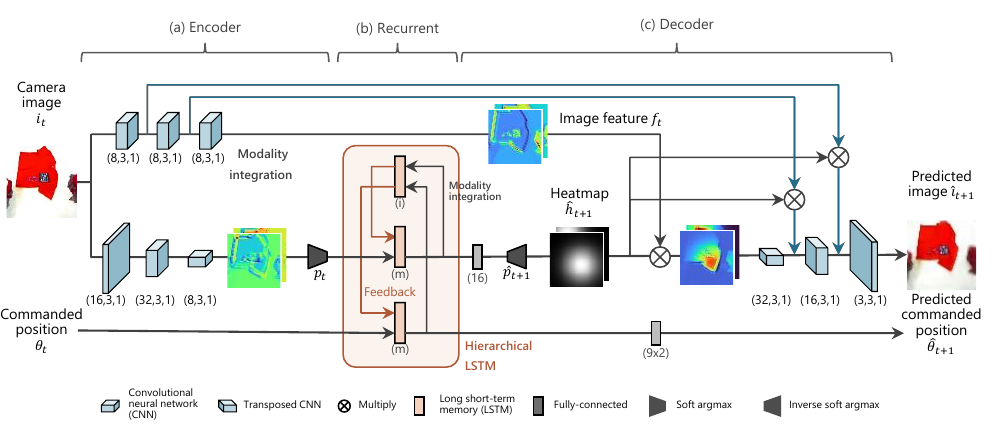}
\caption{Network architecture of HSARNN. Convolutional layers are denoted by (channels, kernel size, stride), and fully connected layers by the output dimension.}
\label{fig:2}
\end{figure}

Figure~\ref{fig:2} shows the architecture of HSARNN, which consists of an encoder (a), a recurrent part (b), and a decoder (c). From the camera image $i_t$ at time $t$, the encoder extracts image features $f_t$ and attention points $p_t$, the positions of objects relevant to the motion, by spatial softmax~\cite{finn2016deep}. The recurrent part, a three-layer hierarchical long short-term memory (LSTM), extracts features according to the temporal characteristics of each sensor. The decoder reconstructs the image from $f_t$ and a heatmap $h_{t+1}$ of the predicted attention points $p_{t+1}$. Because the previous study~\cite{ichiwara2023hsarnn} passed only the final encoder features to the decoder and sometimes reconstructed garments with large shape changes insufficiently, we introduced a U-Net structure~\cite{ronneberger2015unet} that passes the features of each encoder layer to the decoder to improve the accuracy of image reconstruction.

The commanded position, image, and attention points at the next step are predicted from each step of the demonstration data by minimizing
\begin{equation}
L=\frac{1}{T-1}\sum_{t=1}^{T-1}\Bigl[\mathrm{MSE}(\hat{\theta}_{t+1},\theta_{t+1})+\mathrm{MSE}(\hat{i}_{t+1},i_{t+1})+\mathrm{MSE}(\hat{p}_{t+1},p_{t+1})\Bigr],
\label{eq:1}
\end{equation}
where $T$ is the sequence length, $\theta_t$ the commanded position, and MSE the mean squared error; hats denote predicted values.

A feature of this model is that it does not stop at one-step-ahead prediction but generates a reference trajectory up to $N$ steps ahead by feeding the predicted attention points $p_{t+1}$, the predicted joint angles $\theta_{t+1}$, and the internal state of the RNN back into the recurrent part $N$ times. Because the recursion uses the low-dimensional attention points instead of the image, the encoder and decoder need not be computed, which is expected to shorten the inference time.

\subsection{Model predictive control (MPC)}

MPC generates smooth commands that track the predicted reference trajectory within the hardware constraints. The step interval of the reference points is shortened before they are given to MPC (Step~2 in Figure~\ref{fig:1}), which speeds up the motion without changing its path. Simple subsampling, such as dropping every other point for 2$\times$ speed, may drop waypoints such as the grasp position and causes abrupt acceleration and deceleration, whereas temporal compression by MPC keeps all reference points and yields smooth commands within the hardware constraints.

MPC predicts the state with a constant-acceleration model, in which the state $x_k$ consists of position and velocity and the input $u_k$ is acceleration, and minimizes
\begin{equation}
\begin{split}J={}&(x_{N_m}-\hat{x}_{N_m})^{\top}S(x_{N_m}-\hat{x}_{N_m})\\&+\sum_{k=1}^{N_m-1}\Bigl[(x_k-\hat{x}_k)^{\top}Q(x_k-\hat{x}_k)+(u_k-u_{k-1})^{\top}R_1(u_k-u_{k-1})+u_k^{\top}R_2u_k\Bigr],\end{split}
\label{eq:2}
\end{equation}
where $k$ is the step in the prediction horizon counted from 0 at the present, $N_m$ the horizon length, $\hat{x}_k$ the reference state obtained by matching the time-compressed reference points to the control period with a zero-order hold, and $S$, $Q$, $R_1$, and $R_2$ weight matrices. The $S$ and $Q$ terms suppress the deviation from the reference points, the $R_1$ term the change in acceleration per control period, that is, the jerk, and the $R_2$ term the acceleration, and the acceleration input is bounded (Table~\ref{tab:1}). Only the first input $u_0$ is applied to the robot. The problem was built with CasADi~\cite{andersson2019casadi} and solved with OSQP~\cite{stellato2020osqp}.

\begin{figure}[tb]
\centering
\includegraphics[width=\linewidth]{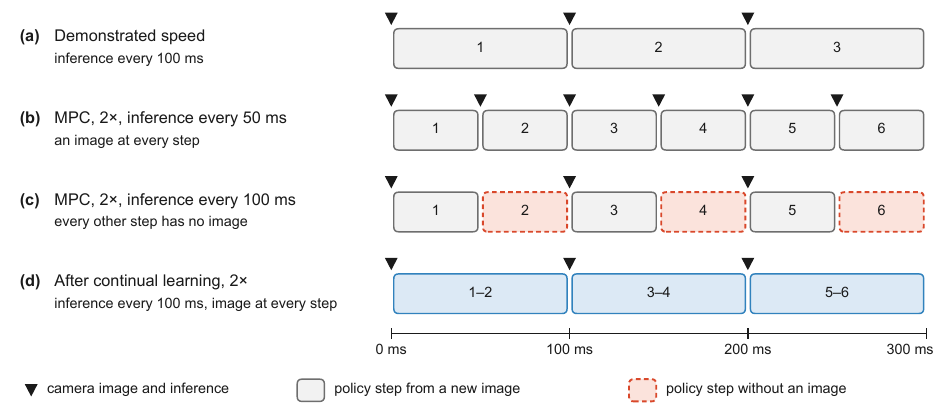}
\caption{Relationship between policy steps and image acquisition (example with a base inference period of 100\,ms). Each box is the motion of one step output by the policy (red dashed boxes are steps that proceed on predictions alone without referring to an image), the numbers are the corresponding demonstrated steps, and $\blacktriangledown$ marks the timing of image acquisition and inference. (a) Demonstrated speed; (b) 2$\times$ speed by temporal compression (inference period 50\,ms); (c) 2$\times$ speed by temporal compression (inference period 100\,ms); (d) policy after continual learning (2$\times$ speed without temporal compression, inference period 100\,ms).}
\label{fig:3}
\end{figure}

\subsection{Acquiring fast motions by continual learning}

Figure~\ref{fig:3} shows how continual learning makes the policy itself acquire fast motions. At the demonstrated speed, a new image is acquired every inference period (for example, 100\,ms), and the motion advances one step at a time (Figure~\ref{fig:3}(a)). Temporal compression with a halved inference period gives 2$\times$ speed with an image at every step (Figure~\ref{fig:3}(b)), but shortening the inference period is limited by the model size and the computer. Temporal compression alone also gives 2$\times$ speed, but an image is then referred to only once every two steps, so trajectory correction may not keep up (Figure~\ref{fig:3}(c)). In contrast, the continually trained policy outputs the motion of two demonstrated steps in one step (Figure~\ref{fig:3}(d)), so it moves at 2$\times$ speed without temporal compression and refers to a new image at every step.

The policy is updated as follows. First, the policy is executed fast as in Figure~\ref{fig:3}(b), and the execution data are recorded at the original step interval, so that one step contains the motion of two demonstrated steps. Next, successful trials are selected on the basis of the task results. Finally, the policy is additionally trained from its current weights only on the selected data. Because the updated policy moves fast with the original inference period, room to shorten the inference period arises again, and temporal compression (Figure~\ref{fig:3}(b)) can be reapplied to collect the next data. Repeating this cycle speeds up the motion step by step beyond the limit of the inference period.

In this way, combining the multi-step prediction of HSARNN, the generation of commands that satisfy hardware constraints by MPC, and continual learning on execution data speeds up the motion under the inference-period constraint while maintaining a high success rate, without additional demonstrations.

\section{Evaluation in simulation}

\subsection{Experimental setup}

\begin{figure}[tb]
\centering
\includegraphics[width=\linewidth]{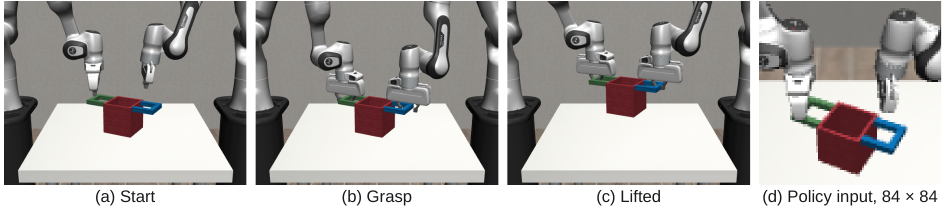}
\caption{Simulation task (robosuite TwoArmLift). (a)--(c) Start, grasp, and lift in one trial. (d) Image given to the policy.}
\label{fig:4}
\end{figure}

Both the simulation and the real-robot evaluations targeted tasks requiring two-arm coordination, in which a grasp deviation of one arm leads to failure, so the effect of the speed-up on the success rate appears readily. In simulation, we used the two-arm lifting task TwoArmLift of robosuite~\cite{zhu2020robosuite} (Figure~\ref{fig:4}), in which two seven-degree-of-freedom arms grasp the handles on both sides of a pot and lift it level. The pot placement was varied within $\pm$3\,cm in each horizontal direction and within $\pm$60$^\circ$ about the vertical axis.

The HSARNN policy took the fixed-camera image and the hand positions and gripper openings of both arms as inputs. The initial policy was trained on 100 demonstrations generated by a scripted controller. MPC was applied to the hand positions, the hand orientations and gripper commands were linearly interpolated, and after MPC the joint velocity, acceleration, and jerk were limited to 90\% of the hardware limits. Table~\ref{tab:1} lists the parameters.

Continual learning repeated the procedure of Section~3.4 four times to obtain policies for 1.5, 2, 2.5, and 3$\times$ speed in turn. In each round, the previous policy was run at the target speed with temporal compression and a shortened inference period, and 100 successful executions were collected. The policy was updated from the previous weights with 90 of them for training and 10 for validation, and the weights with the most successes on 100 random placements, separate from those for evaluation, were adopted.

In the evaluation, the inference period was fixed at 100\,ms, and at each speed from 1.5 to 3$\times$ we compared the MPC-only condition, in which the initial policy was executed with temporal compression alone, with the after-continual-learning condition, in which the policy trained up to that speed was executed without temporal compression (MPC still interpolates and smooths between reference points). The initial policy at the demonstrated speed (1$\times$) gave the baseline. A trial was successful if the bottom of the pot rose 10\,cm or more above the table within 20\,s, the tilt of the pot was then 30$^\circ$ or less, and no joint exceeded its velocity, acceleration, jerk, or range limits. Each condition had 300 trials (three random seeds $\times$ 100 common placements) and was evaluated by the success rate and the median completion time of successful trials.

\begin{table}[tb]
\tbl{Parameters of MPC and learning on the real robot and in simulation.}
{\small\begin{tabular}{p{0.30\linewidth}p{0.31\linewidth}p{0.31\linewidth}}
\toprule
Item & Real robot (garment folding) & Simulation (two-arm lift) \\
\midrule
Hardware & 8 DoF $\times$ 2 (AIREC-Basic) & 7 DoF $\times$ 2 (Franka Panda) \\
Demonstration data & Teleoperation, 162 & Scripted controller, 100 \\
Commands & Angles of the 8 joints and gripper of both arms (18-D) & Positions (3-D), orientations (6-D), and grippers (1-D) of both hands, 20-D in total \\
Image & 64$\times$64 pixels, head camera & 84$\times$84 pixels, fixed camera \\
Number of attention points $K$ & 8 & 16 \\
Control frequency & 200\,Hz & 100\,Hz \\
Prediction horizon & 30 steps & 20 steps \\
Weight $Q$ (position) & 100 & 100 \\
Weight $S$ (terminal position, terminal velocity) & 10, 1 & 400, 0 \\
Weights $R_1$; $R_2$ & 3; $10^{-4}$ & $10^{-4}$; $10^{-4}$ \\
Upper limit of input (acceleration) & 100\,rad/s$^2$ & 10\,m/s$^2$ \\
\bottomrule
\end{tabular}}
\label{tab:1}
\end{table}

\subsection{Results}

\begin{figure}[tb]
\centering
\includegraphics[width=0.62\linewidth]{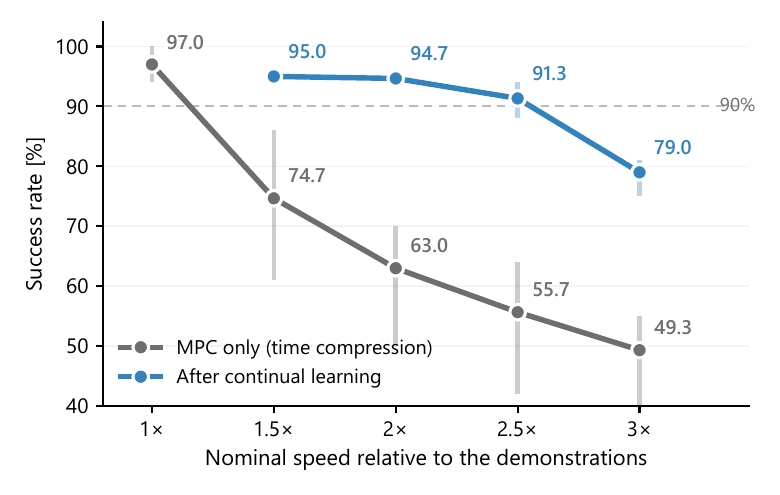}
\caption{Simulation results (inference period 100\,ms): success rate versus speed ratio relative to the demonstrations. Each point is 300 trials (three seeds $\times$ 100 placements), and vertical lines show the range over the three seeds.}
\label{fig:5}
\end{figure}

As shown by the grey line in Figure~\ref{fig:5} and the MPC-only columns of Table~\ref{tab:2}, MPC alone shortened the completion time of successful trials from 5.71\,s at 1$\times$ speed to 3.83, 2.94, 2.39, and 2.05\,s at 1.5, 2, 2.5, and 3$\times$ speed, and all but one of the 1,200 trials satisfied the joint constraints. The success rate, however, dropped from 97.0\% to 74.7, 63.0, 55.7, and 49.3\%, consistently across the three seeds.

\begin{figure}[tb]
\centering
\includegraphics[width=\linewidth]{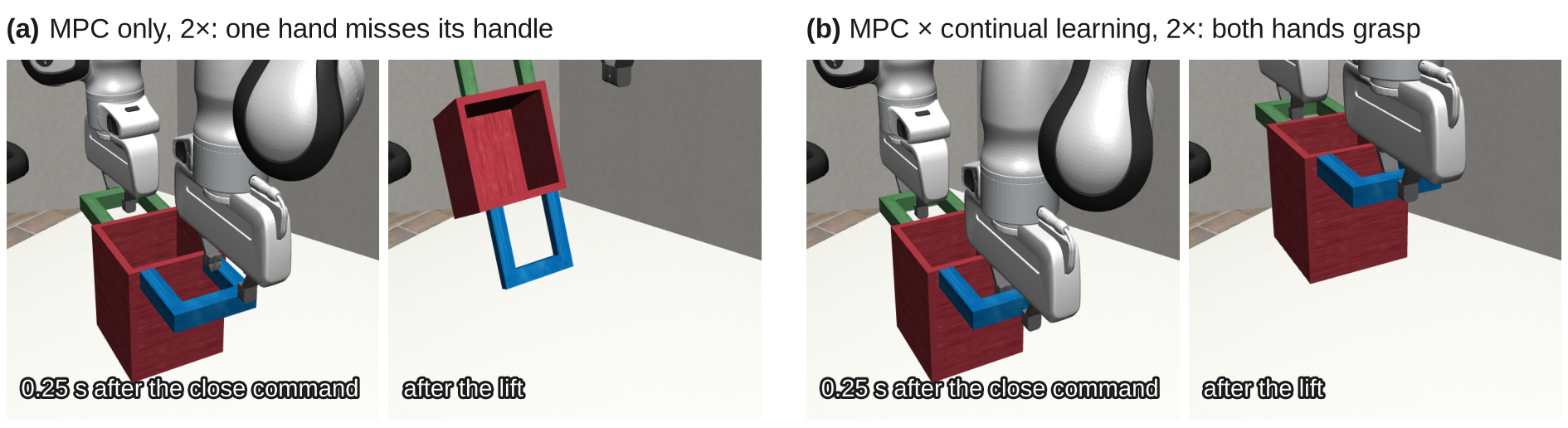}
\caption{The same pot placement executed at 2$\times$ speed. (a) MPC only: one hand closes beside its handle, and the pot hangs from the other hand. (b) After continual learning: both hands grasp the pot and lift it.}
\label{fig:6}
\end{figure}

The cause of failure was the deviation of the grasp position. In 469 of the 472 unsuccessful trials, at least one gripper closed without holding a handle (Figure~\ref{fig:6}(a)), and the pot could not be lifted with both hands. The median distance between the commanded hand position and the handle centre at gripper closure widened from 10.9\,mm at 1$\times$ speed to 20.2--24.9\,mm, because more steps proceeded without referring to an image and the correction for the pot placement could not keep up.

\begin{table}[tb]
\tbl{Simulation results (inference period 100\,ms; 300 trials each = three seeds $\times$ 100 placements). Numbers in parentheses are the numbers of successes per seed, and the times are medians over successful trials.}
{\small\setlength{\tabcolsep}{3pt}\begin{tabular}{lrrrrrr}
\toprule
 & \multicolumn{3}{c}{MPC only} & \multicolumn{3}{c}{After continual learning} \\
\cmidrule(lr){2-4}\cmidrule(lr){5-7}
Speed & Successes & Rate [\%] & Time [s] & Successes & Rate [\%] & Time [s] \\
\midrule
1$\times$ & 291 (94/97/100) & 97.0 & 5.71 & -- & -- & -- \\
1.5$\times$ & 224 (86/61/77) & 74.7 & 3.83 & 285 (95/94/96) & 95.0 & 3.89 \\
2$\times$ & 189 (70/50/69) & 63.0 & 2.94 & 284 (94/95/95) & 94.7 & 3.00 \\
2.5$\times$ & 167 (61/42/64) & 55.7 & 2.39 & 274 (88/92/94) & 91.3 & 2.45 \\
3$\times$ & 148 (55/38/55) & 49.3 & 2.05 & 237 (75/81/81) & 79.0 & 2.13 \\
\bottomrule
\end{tabular}}
\label{tab:2}
\end{table}

With continual learning (blue line in Figure~\ref{fig:5}), the success rates at 1.5, 2, 2.5, and 3$\times$ speed were 95.0, 94.7, 91.3, and 79.0\% with the inference period fixed at 100\,ms. These exceed the MPC-only condition by 20.3--35.6 percentage points for all three seeds, and the spread over the seeds narrowed from 17--25 to 1--6 percentage points, giving stable performance independent of the random seed of the initial weights. The grasp distance decreased to 12.0--13.5\,mm, approaching the 10.9\,mm at 1$\times$ speed, and both hands grasped the handles even in placements where MPC only failed (Figure~\ref{fig:6}(b)). The completion times, 3.89, 3.00, 2.45, and 2.13\,s, differed by only 0.06--0.08\,s from MPC only. The success rate at 3$\times$ speed remained 79.0\%, presumably because the travel per step tripled, so that slight prediction errors of the policy and tracking delays under hardware constraints more easily affected the grasp. Continual learning thus greatly improves the success rate without shortening the inference period while keeping the working speed of MPC only.

\section{Real-robot evaluation}

\subsection{Experimental setup}

We next verify the method in long-term real-world operation through a public garment-folding demonstration by a dual-arm robot. Like the two-arm lift in simulation, garment folding requires two-arm coordination and involves deformation, so a slight grasp deviation caused by the speed-up decides success or failure. The demonstration was held at the Moonshot Park in the Future Life Experience venue of Expo~2025 Osaka, Kansai, from 6 to 18 August 2025, except the closed day of 12 August. More than 15,000 visitors came, and folding was demonstrated about 410 times per day.

\begin{figure}[tb]
\centering
\includegraphics[width=\linewidth]{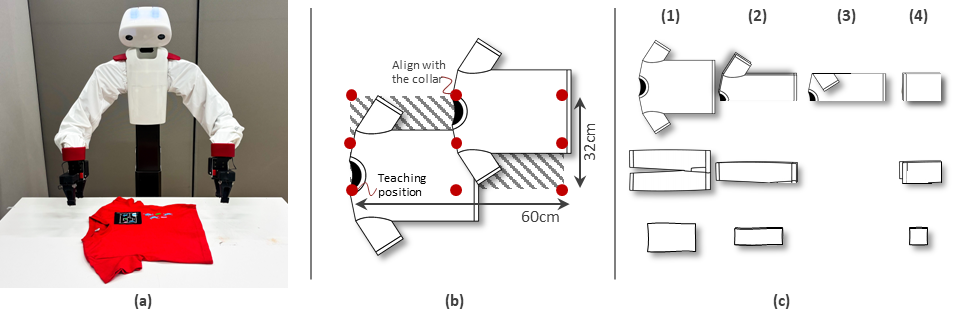}
\caption{Experimental environment and folding steps. (a) AIREC-Basic and the T-shirt. (b) Top view of the worktable (hatched area: area where the garment is placed; red dots: demonstration positions). (c) Folding steps.}
\label{fig:7}
\end{figure}

\begin{figure}[tb]
\centering
\subfloat[]{\includegraphics[width=\linewidth]{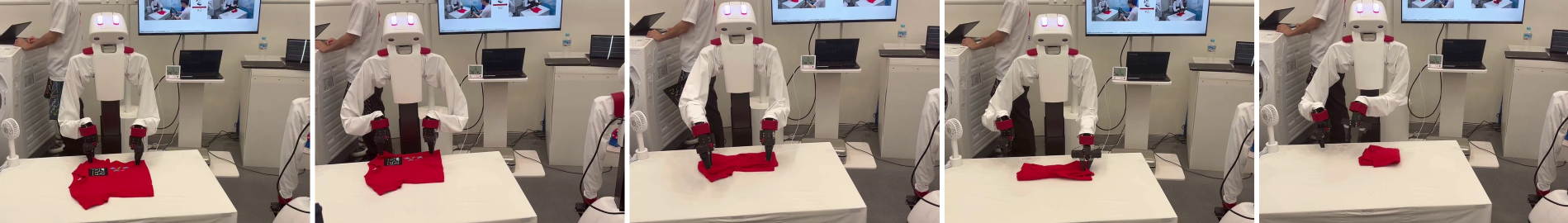}}\\
\subfloat[]{\includegraphics[width=\linewidth]{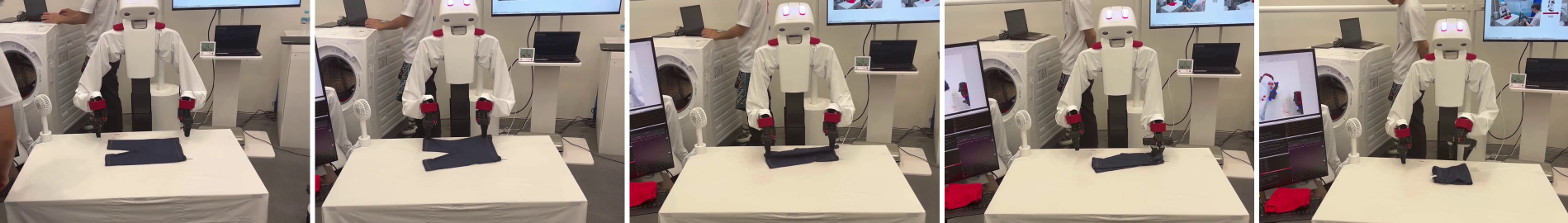}}
\caption{Autonomous garment folding at the venue. (a) Red T-shirt; (b) blue trousers.}
\label{fig:8}
\end{figure}

The mobile dual-arm robot AIREC-Basic~\cite{ito2026airec} folded a garment placed in a designated area of the worktable (Figure~\ref{fig:7}(a) and (b)). Three children's garments suited to the reach of the arms were prepared: a red T-shirt and blue trousers for the public demonstration, and a yellow handkerchief used only for demonstration data. Folding consists of four steps (Figure~\ref{fig:7}(c)): the robot pulls the garment towards itself with both hands, folds it in half, tucks the sleeves in (T-shirt only), and folds it in half again. Because the shape of the garment and the formation of wrinkles change with how it is pulled, the robot must fold it according to that state. Figure~\ref{fig:8} shows folding at the venue.

The demonstrations were collected by teleoperation combining SHC (Soft Homing Control)~\cite{ito2026airec}, which stabilizes the posture of the redundant leader arm, and IGBT (Input-Gated Bilateral Teleoperation)~\cite{kanai2026igbt}, which presents force feedback to the operator. Six demonstrations at each position in Figure~\ref{fig:7}(b) gave 54 per garment and 162 in total. Training used 10\,Hz time series of head-camera images and joint angles, and one demonstration lasted at most about 35\,s.

A trial was successful if the robot completed the last fold and the final shape roughly matched that of the demonstrations; minor wrinkles and fold deviations within about 20\% of the garment size were accepted. The evaluation used the records of the 11 days from 7 August, when result recording began, comprising 4,530 trials.

The evaluation period is divided into three. In period A (7--11 August), the initial policy, trained on 162 demonstrations collected at the venue before the opening, was executed at 2$\times$ speed with a shortened inference period and MPC. On 12 August, the layout of the exhibition area was changed, and the policy was retrained on 162 demonstrations re-collected in the new environment. In period B (13--16 August), this policy was executed in the same way. After closing on the 16th, the policy was continually trained on 88 successful trials of period B with a particularly good folding finish. In period C (17--18 August), the updated policy was executed with an inference period of 100\,ms without temporal compression. In an additional verification of repeating the cycle of Section~3.4, the 50-ms inference period and temporal compression were reapplied to the updated policy, which had come to move at 2$\times$ speed through continual learning, to execute it at 4$\times$ the demonstrated speed.

The speed is evaluated by the motion time in the records of the demonstration data of the 12th and of the executions in period B, in period C, and at 4$\times$ speed.

\subsection{Results}

\begin{figure}[tb]
\centering
\includegraphics[width=0.85\linewidth]{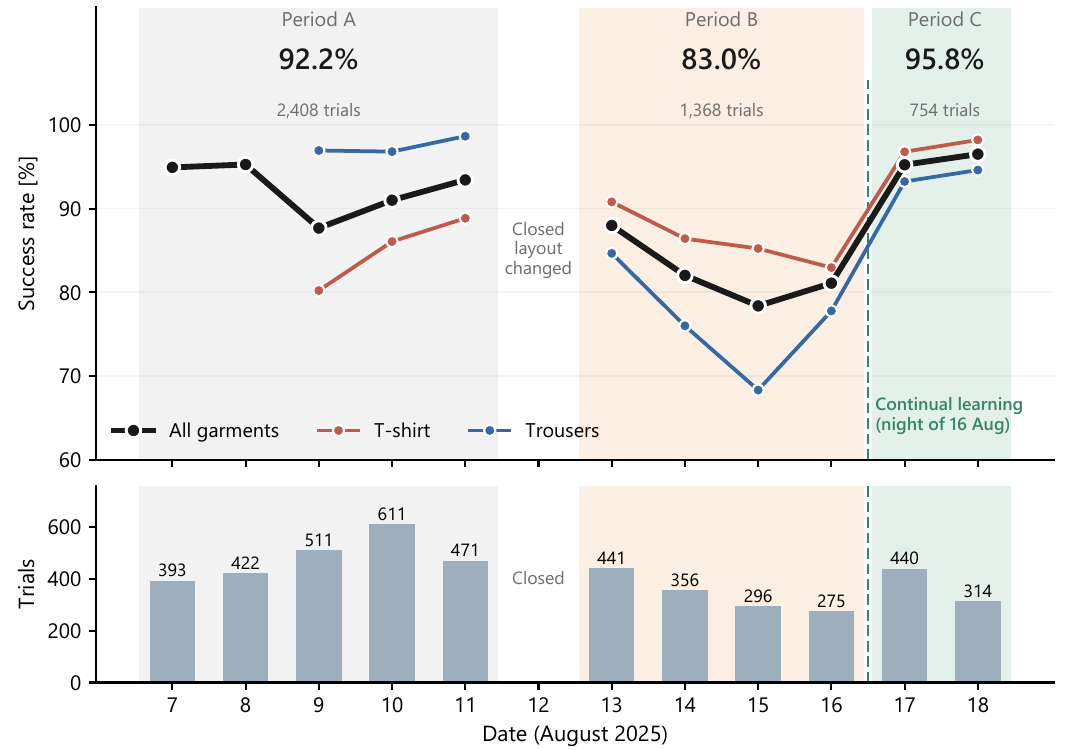}
\caption{Daily success rates and numbers of trials in the public demonstration. The top panel shows the success rates overall and per garment and the success rate of each period; the bottom panel shows the numbers of trials. The grey area marks 12 August, a closed day, on which the layout was changed and the demonstration data were re-collected. The dashed line marks the continual learning performed after closing on the 16th. Values for 7--8 August are daily totals, and those from the 9th on are based on trial-level records.}
\label{fig:9}
\end{figure}

Figure~\ref{fig:9} shows the daily results. Of the 4,530 trials, 4,076 were successful (90.0\%). In period A, 2,219 of 2,408 trials were successful (92.2\%). After the layout change, only 1,135 of 1,368 trials were successful in period B (83.0\%), and the daily success rate for the trousers fell to 68.3\% on 15 August. In period C, after continual learning on the 88 successful trials of period B, 722 of 754 trials were successful (95.8\%), exceeding period B by 12.8 percentage points and also the 92.2\% of period A, before the layout change.

\begin{figure}[tb]
\centering
\includegraphics[width=\linewidth]{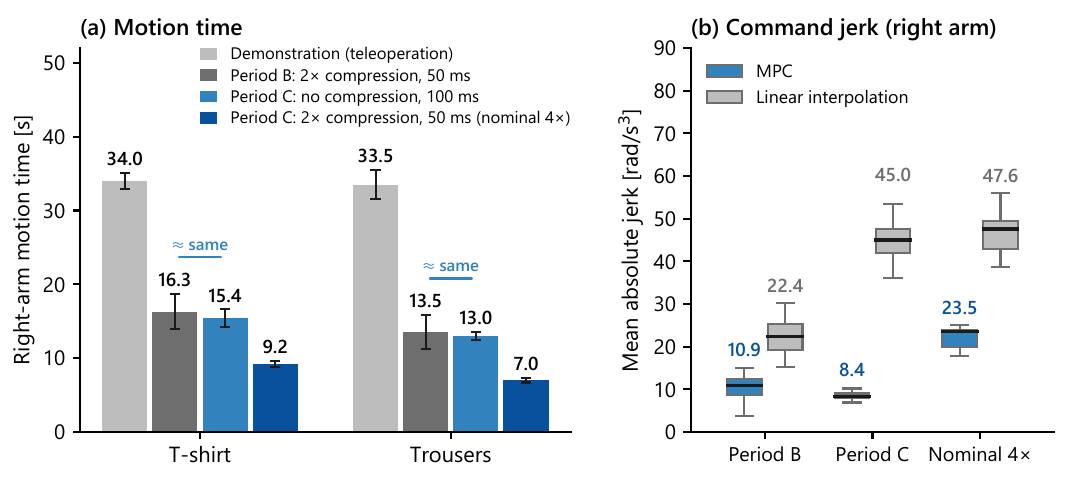}
\caption{Motions obtained from the records of the public demonstration. (a) Motion time (mean and standard deviation). Demonstration is the demonstration data of the 12th, period B the records before continual learning (13--15 August), period C the records after continual learning, and 4$\times$ the records in which temporal compression was reapplied to the continually trained policy. (b) Mean absolute jerk of the joint-angle commands reconstructed by MPC and by linear interpolation from the same reference points.}
\label{fig:10}
\end{figure}

Figure~\ref{fig:10}(a) compares the motion times of the right arm. The demonstrations took 34.0\,s for the T-shirt and 33.5\,s for the trousers, and period B at 2$\times$ speed by MPC took 16.3\,s and 13.5\,s. In period C, without temporal compression and with the inference period extended from 50\,ms to 100\,ms, the times were 15.4\,s and 13.0\,s, about the same as in period B, showing that the policy itself came to output fast motions. In the 4$\times$ trials, the times were 9.2\,s and 7.0\,s, 0.5--0.6 times those of period C and 0.21--0.27 times those of the demonstrations. Adding temporal compression to the speed incorporated by continual learning thus achieved folding at about four times the demonstrated speed without additional demonstrations.

To examine smoothness, MPC with the execution settings was rerun offline on the saved reference trajectories at their recorded reception times to reconstruct the 200-Hz joint-angle commands, which were compared with linear interpolation of the same reference points (Figure~\ref{fig:10}(b)). The median right-arm jerk in period B was 10.9\,rad/s$^3$ with MPC and 22.4\,rad/s$^3$ with linear interpolation. In period C, where the interval between reference points lengthened to 100\,ms, linear interpolation rose to 45.0\,rad/s$^3$, whereas MPC gave 8.4\,rad/s$^3$, at the level before continual learning. At 4$\times$ speed, MPC gave 23.5\,rad/s$^3$, about half the 47.6\,rad/s$^3$ of linear interpolation. MPC gave lower jerk than linear interpolation for both arms in all compared records, so it interpolates smoothly even after the policy outputs fast motions.

The proposed method thus achieves both a high success rate and a high working speed in long-term real-world operation without shortening the inference period.

\section{Discussion}

\subsection{Common findings in simulation and on the real robot}

In both simulation and the real robot, continual learning made the policy itself acquire fast motions and a high success rate without shortening the inference period. In simulation at 2.5$\times$ speed, the continually trained policy reached 91.3\% against 55.7\% with MPC only. On the real robot, the continually trained policy kept a motion time similar to that before continual learning even with the inference period extended from 50\,ms to 100\,ms, with a success rate of 95.8\%. In both, adding temporal compression to the continually trained policy enabled faster execution: step by step from 1.5$\times$ to 3$\times$ in simulation, and 4$\times$ after one update on the real robot.

The mechanisms of the success-rate gain, however, differ. In simulation, MPC-only execution reduced the steps referring to an image and shifted the grasp position, and the continually trained policy, which refers to an image at every step, reduced the deviation. On the real robot, the success rate dropped after the layout change, and the update with successful trials recorded in the new environment raised it. This update was performed overnight with data accumulated during operation and deployed from the next day without additional demonstrations. Continual learning on execution data thus brings both speed-up and adaptation to environmental changes.

\subsection{Synergy between MPC and continual learning}

The inference period was shortened only during data collection, and the continually trained policy moved fast with the original 100\,ms. On the real robot, reapplying the temporal compression with the 50-ms period achieved 4$\times$ speed, whereas 4$\times$ speed with MPC only and an image at every step would require inference every 25\,ms, which may be infeasible depending on the model size and the computer. The method thus incorporates temporary fast executions by MPC into the speed of the policy itself and then compresses that policy again, so the inference period needs to be shortened by only one stage, and the working speed can exceed the limit set by the computer.

MPC also plays two roles. First, it speeds up the motion within the hardware constraints without dropping reference points, producing feasible data for continual learning; in simulation, all but one of the 1,200 trials up to 3$\times$ speed stayed within the joint limits. Second, it interpolates smoothly between the reference points of the continually trained policy, whose travel per step is larger; on the real robot, the jerk stayed at the level before continual learning even with a 100-ms interval. The smoothly executed successful records become the data for the next continual learning. MPC and continual learning thus compensate for each other's limits and form a cycle that raises the working speed step by step while keeping the motion smooth and feasible.

\subsection{Limitations}

This method has two limitations. First, the speed-up has an upper limit that depends on the required accuracy of the task and the hardware constraints. In simulation, the success rate at 3$\times$ speed remained at 79.0\%. This is considered to be because the travel per step increased to three times that of the demonstrations, so that slight prediction errors of the policy and tracking delays caused by acceleration and deceleration limits more easily affected the grasp accuracy. Second, in this public demonstration, the selection of the 88 high-quality successful trials used for continual learning relied on visual judgement by the operators. Introducing automatic evaluation of the folding finish with image recognition or vision-language models and extending the method to a framework that autonomously performs everything from data collection to selection and policy updating without human intervention are future work.

\section{Conclusion}

We proposed a method that makes the policy itself acquire fast motions by repeating fast execution with MPC and continual learning on its execution data, which raises the working speed step by step under the inference-period constraint without additional demonstrations.

In a simulated two-arm lift at 2.5$\times$ speed with a fixed inference period, MPC temporal compression alone lowered the success rate from 97.0\% at the demonstrated speed to 55.7\%, whereas the continually trained policy maintained 91.3\%.

In a two-week public garment-folding demonstration at Expo~2025 Osaka, Kansai, the success rate was 90.0\% over all 4,530 trials. The policy, updated overnight with the execution data of successful trials, moved at twice the demonstrated speed without shortening the inference period, and the success rate rose from 83.0\% to 95.8\%. Reapplying temporal compression to the updated policy enabled execution at four times the demonstrated speed. In future work, we will automate the process from data selection to policy update so that the robot improves its performance autonomously in long-term operation.

\section*{Acknowledgements}
This work was supported by the JST Moonshot R\&D Program under Grant~\mbox{JPMJMS2031}.

\section*{Disclosure statement}
No potential conflict of interest was reported by the authors.

\bibliographystyle{tfq}
\bibliography{refs}

\end{document}